\documentclass[conference]{IEEEtran}
\IEEEoverridecommandlockouts
\usepackage{cite}
\usepackage{amsmath,amssymb,amsfonts}
\usepackage{algorithmic}
\usepackage{graphicx}
\usepackage{textcomp}
\usepackage{xcolor}
\usepackage{graphicx}
\usepackage{subcaption} 
\usepackage{multirow}
\usepackage{orcidlink}
\newcommand{\etal}{et~al.}

\def\BibTeX{{\rm B\kern-.05em{\sc i\kern-.025em b}\kern-.08em
    T\kern-.1667em\lower.7ex\hbox{E}\kern-.125emX}}
\begin{document}

\title{Detection of Moving Objects via an Event-based Camera and a Fast Steering Mirror\\

}

\author{\IEEEauthorblockN{Chathushka Ranasinghe\orcidlink{0009-0005-8556-1337}, Charith Premachandra\orcidlink{0000-0002-8662-4652}, U-Xuan Tan\orcidlink{0000-0002-5757-1379}}
\IEEEauthorblockA{\textit{Engineering Product Development Pillar} \\
\textit{Singapore University of Technology and Design}\\
Singapore \\
\{chathushka, charith\_hanchapola, uxuan\_tan\}@sutd.edu.sg  }
}

\maketitle

\begin{abstract}
Bio-inspired event cameras have attracted increasing attention from the research community due to their unique sensing characteristics compared to traditional frame-based cameras. These characteristics include asynchronous pixel-level sensing, sparse event representation, low latency, and high dynamic range. Among various perception tasks, detecting distant moving objects, such as drones, using a fast steering mirror (FSM) is an emerging research direction. FSM-based optical steering systems offer advantages such as high angular resolution, low jitter, and fast step response, enabling accurate target observation. However, FSM mirror motion with a stationary event camera is equivalent to the ego-motion of a virtual camera. This apparent motion generates events from both static background and independently moving objects. Existing ego-motion compensation methods are mainly based on optimization, which can be computationally expensive, or on sensor-aided approaches such as IMU measurements, which do not exploit the advantages of FSM-based optical steering. In this paper, we propose a real-time FSM-event pipeline for ego-motion compensation and moving object detection under active optical steering. Specifically, we design a nonlinear event warping function for a dual-axis tip-tilt FSM that removes ego-motion from the asynchronous event stream using measured FSM rotation angles. Moving objects are then segmented from the warped events via dynamic thresholding, and clustering. Experimental results on indoor FSM sequences demonstrate that the proposed method achieves pixel-event density and IWE variance comparable to event-only optimization-based methods under different FSM motion, while requiring substantially lower computation and supporting real-time operation. The compensated pipeline also improves moving object detection relative to using uncompensated events, with over $\mathbf{90\%}$ fewer background events wrongly
classified as moving at higher FSM speeds on our sequences.

\end{abstract}


\section{Introduction}
Event-based cameras, inspired by the biological retina \cite{intro,survey}, have attracted growing research interest due to their unique sensing paradigm and several advantages over conventional imaging systems. Conventional frame-based cameras form images by accumulating light over fixed exposure intervals, whereas event-based cameras asynchronously capture changes in scene brightness. In an event-based camera, each pixel detects a brightness change (increase or decrease) and outputs a spike (positive or negative) when the change exceeds a contrast threshold. Unlike a frame-based camera, which produces frames at a fixed rate, each pixel operates asynchronously and generates a stream of events with microsecond temporal resolution. In addition, owing to their very high dynamic range of approximately 140 dB (compared to 60 dB for standard cameras)~\cite{survey}, as well as their low power consumption and bandwidth requirements, event cameras are well suited for applications such as motion segmentation \cite{ms1,ms2,ms3}, optical flow estimation \cite{op1,op2,op3}, depth estimation \cite{de1, de3}, object detection~\cite{jstr,evrt}, and simultaneous localization and mapping (SLAM) \cite{slam2,slam3}.
\\ \indent
When the scene of interest lies outside a fixed field of view, as in
long-range observation, the camera's line of sight must be steered. To steer a camera's line of sight, two main approaches are commonly used. The first approach mounts the camera on a rotating platform \cite{rotplat1,rotplat2}. The second approach employs a fast steering mirror (FSM), where the camera remains stationary while the mirror adjusts the optical line of sight, a configuration commonly used in space applications \cite{fsm1,fsm2}. FSM is particularly advantageous compared with a rotating platform, because only a lightweight mirror is actuated. This yields low inertia, a faster step response, higher angular resolution, low jitter, and finer line-of-sight steering than rotating the entire camera platform \cite{fsm1,fsm2}. Equivalently, a fixed camera observing the scene through an FSM can be treated as a virtual camera with a time-varying line-of-sight orientation. In an event camera, this virtual ego-motion generates events from two sources. First, camera ego-motion produces events from both the static background and foreground objects. Second, independently moving objects generate additional events that overlay those caused by ego-motion. To detect independently moving objects reliably, the ego-motion component must therefore be compensated first.
\\ \indent Several existing works perform motion segmentation by separating moving objects from the static background after restoring a sharp event image. One class of methods uses gradient-descent-based motion compensation \cite{ms1,ms2}, which can be computationally expensive. Another class employs sensor-aided approaches that apply nonlinear warping based on IMU measurements within a short time window, following rigid-body kinematics \cite{imu}.
\\ \indent
In this paper, we propose a real-time FSM-event pipeline for moving object detection by motion compensation. After warping events with measured mirror motion, dynamic foreground regions are extracted from the compensated events using linear dynamic-threshold segmentation, and moving objects are detected with a lightweight simple-grid clustering algorithm.
\\ \indent
The main contributions of this paper are as follows:
\begin{itemize}
\item We propose a FSM-driven 3D rotational and translational motion compensation algorithm that warps events using tip-tilt angles from FSM to compensate for image-plane event displacements.
\item  We implement a real-time detection pipeline that detects moving objects from
motion compensated events while actively steering the field of view with an
FSM.
\item  We show that the proposed method achieves lower computational cost than
state-of-the-art event-only optimization-based approaches, while reaching
comparable pixel-event density and IWE variance under different FSM motion. Furthermore, it suppresses background events more effectively while better preserving events generated by independently moving objects than the uncompensated event stream.
\end{itemize}

\section{Related Work}

\subsection{Event-Only Ego-Motion Compensation by Optimization}
A large body of work estimates motion directly from events by finding warps that produce sharp event images. Gallego et al.\cite{ms4} introduced a unifying contrast-maximization framework that estimates motion and related quantities such as depth and optical flow by warping events to maximize the sharpness of the accumulated event image. Mitrokhin~\etal~\cite{mitrokhin2018} estimate ego-motion from events in two stages, with coarse motion minimization on the time image $T$ followed by fine refinement on the count image $I$, and then use residual events for moving object detection and tracking. Stoffregen et al.~\cite{ms2} formulate event-based motion segmentation through motion compensation, jointly associating events with independently moving objects and recovering motion parameters that maximize event alignment. Building on the contrast-maximization principle, Yamaki et al.~\cite{ms1} propose an iterative variational approach that alternately estimates dominant motion and peels residual events for subsequent segmentation. Zhou et al.~\cite{ms3} address motion segmentation with spatio-temporal graph cuts, combining event graph partitioning with motion-model reasoning.
These optimization-based methods can achieve accurate compensation and segmentation when sufficient events and computation are available. However, iterative solvers are often computationally expensive, which limits their suitability for low-latency operation, especially at higher spatial resolutions or under continuous optical steering.

\subsection{Sensor-Aided Ego-Motion Compensation}
Sensor-aided methods obtain ego-motion from an auxiliary sensor and warp events accordingly, reducing computational cost relative to contrast-maximization pipelines. Zhao et al.~\cite{imu} compensate rotational camera ego-motion using IMU measurements within short time windows and apply a nonlinear warping model based on rigid-body kinematics. After compensation, dynamic regions are separated by thresholding on time images, followed by clustering for real-time moving object detection on aggressively moving platforms.
Such IMU-aided pipelines demonstrate that known rotational motion can support real-time event-based detection. However, these methods are designed for a moving camera whose rotation is measured by an IMU. In our setup, the event camera stays fixed, and only the FSM steers the line of sight. This virtual ego-motion comes from tip-tilt motion of the mirror in the reflected optical path, not from rotation of the camera body as measured by an IMU. As a result, IMU-based compensation cannot be used directly. Instead, we warp events with an FSM-driven model that uses the measured mirror angles.
\subsection{Fast Steering Mirrors for Line-of-Sight Control}
To steer camera's field of view, one may rotate the entire platform or actuate a steering mirror while keeping the camera fixed. Fast steering tip-tilt mechanisms are widely used in space and large-telescope optical systems because they provide precise line-of-sight control with low inertia~\cite{fsm1,fsm2}. Compared with rotating the full camera assembly, an FSM offers faster step response, higher angular resolution, and lower jitter, which is attractive for observing distant targets with high-focal-length optics.
Despite these advantages, FSM scanning introduces apparent scene motion on the event sensor. For an event camera, this virtual ego-motion generates events from both static background and independently moving objects. The prior literature on FSM mainly addresses optical pointing and image-motion control for conventional imaging, whereas event-based compensation and segmentation under measured FSM telemetry remain much less explored.

In summary, optimization-based approaches estimate ego-motion from events at high computational cost, while sensor-aided methods such as~\cite{imu} achieve real-time compensation using IMU-measured camera rotation. Our work follows the sensor-aided paradigm but replaces IMU camera-body motion with FSM tip-tilt measurements for a stationary high-focal-length event camera. We design a nonlinear event warping function from measured dual-axis tip-tilt mirror angles, then segment moving objects from the compensated stream by dynamic thresholding and lightweight clustering, targeting real-time background-event suppression and detection during active optical steering.

\section{System Overview and Problem Formulation}

\subsection{Sensing Setup}
\label{sec:sensing_setup}
\begin{figure}[tb]
  \centering
  \includegraphics[width=\linewidth]{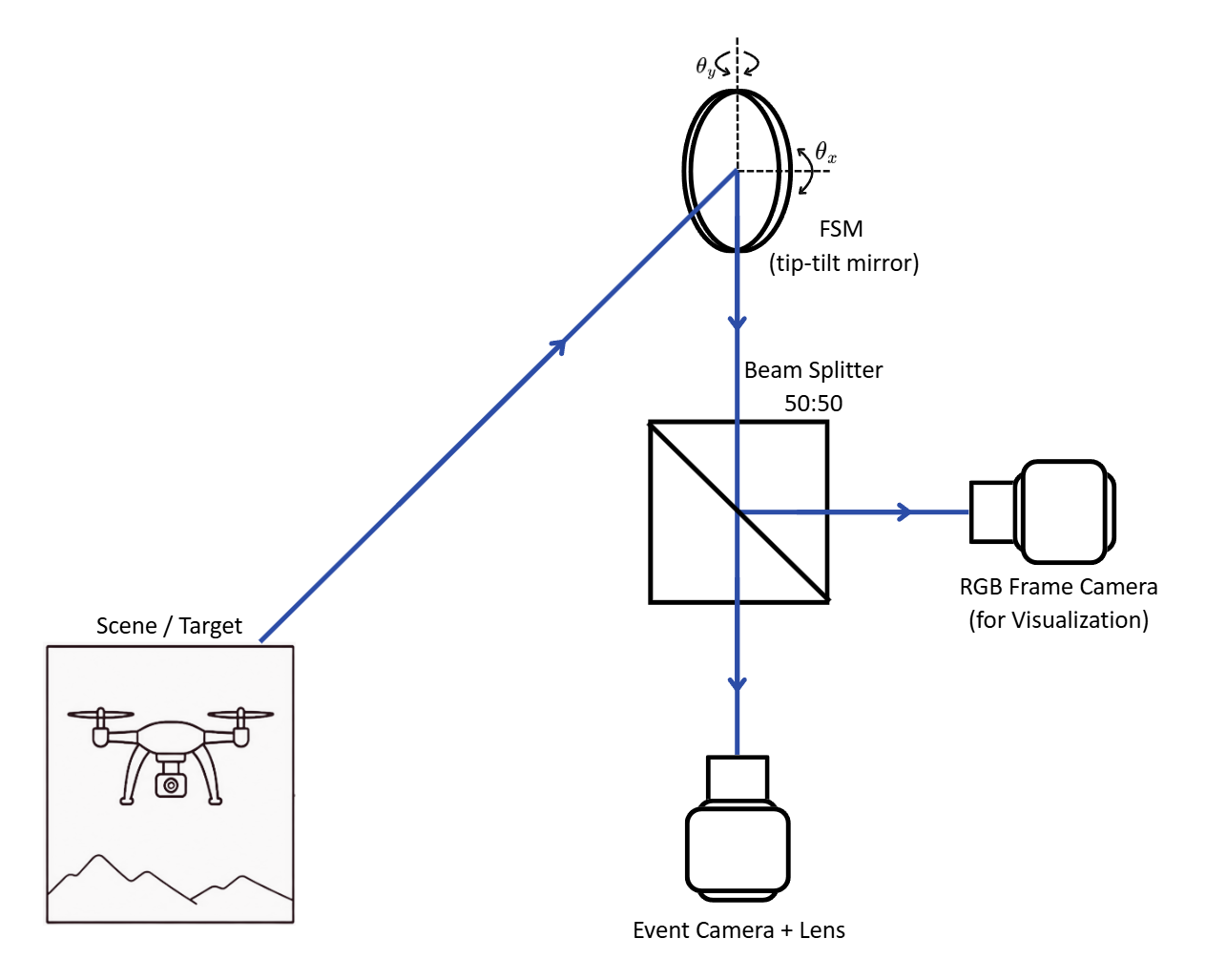}
  \caption{FSM-event sensing setup. A stationary event camera observes the scene through a dual-axis FSM. A $50{:}50$ beam splitter shares the same optical path with an RGB camera for visualization.}
  \label{fig:system}
\end{figure}

As shown in Fig.~\ref{fig:system}, our system combines a stationary event camera
with a dual-axis tip-tilt FSM that steers the line of sight. A beam splitter provides a shared view to an RGB camera for visualization only (not used by the algorithm), and measured FSM angles are synchronized with the events for later compensation. Further hardware details of the experimental setup are provided in Section~\ref{sec:setup}.

\subsection{Virtual Ego-Motion Induced by the FSM}
Because the event camera is stationary, changes in the observed scene are caused by tip-tilt motion of the FSM. Equivalently, the fixed event camera observing the scene through the FSM can be treated as a virtual camera with a time-varying line of sight. This virtual ego-motion has two components: a rotational part, associated with the change in viewing direction, and a translational part, associated with the mirror-induced shift of the optical path. Both differ from IMU-measured rotation of a moving camera platform.

As a result, both static background structure and independently moving foreground objects generate events during FSM steering. Events from the static background often dominate the stream, making distant moving targets harder to detect. Therefore, both rotational and translational effects of the FSM-induced ego-motion must be compensated before moving objects can be reliably segmented from the event stream.

\subsection{Problem Formulation}
\label{sec:problem}
Given an event stream captured while the FSM steers the line-of-sight, our goal is to compensate the FSM-induced virtual ego-motion and then separate independently moving objects from the static background. Let $\mathcal{E}=\{e_k\}_{k=1}^{N}$ with $e_k=(x_k,y_k,t_k,p_k)$ denote
the events in a window of length $\delta t$, and let $\{\theta_x(t),\theta_y(t)\}$ be the synchronized tip-tilt FSM angles.
Using these angles, we warp each event to a common reference time to remove the rotational and translational components of the virtual ego-motion. After compensation, events consistent with the static background are suppressed, while residual events associated with independently moving objects are retained and clustered for detection. The overall pipeline is detailed in Section~\ref{sec:method}.

\section{Methodology}
\label{sec:method}
\begin{figure}[tb]
  \centering
  \includegraphics[width=\linewidth]{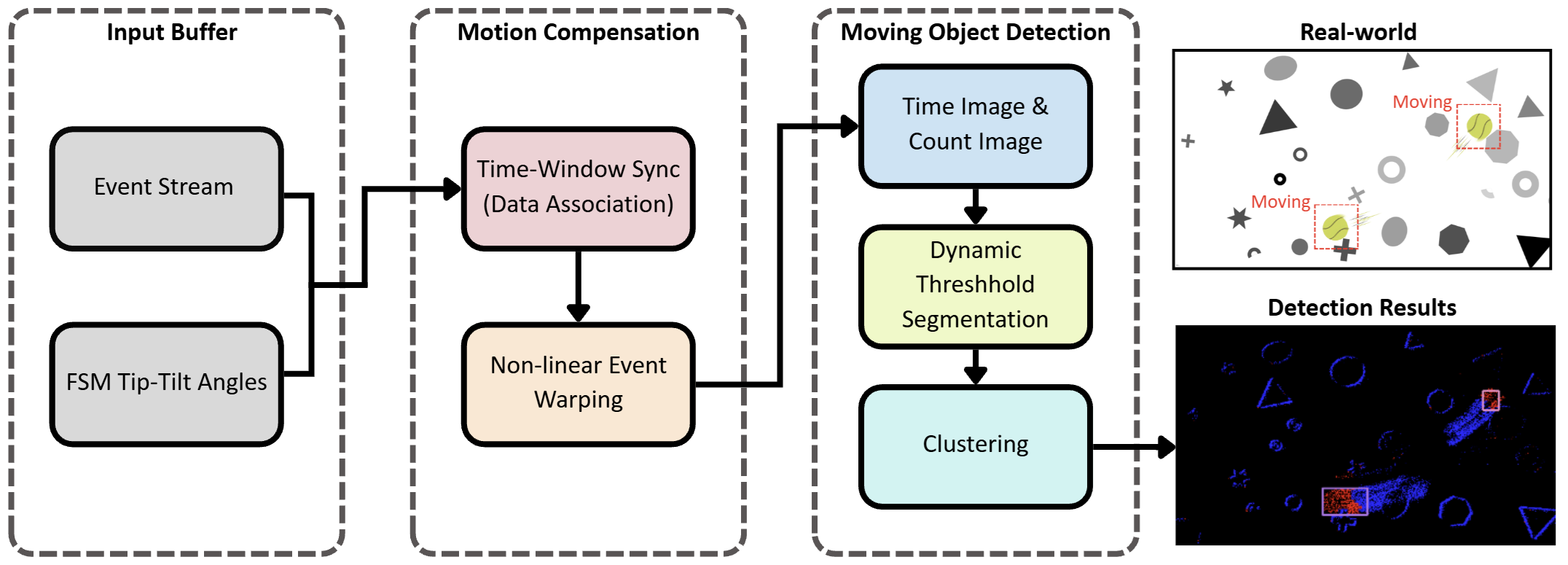}
  \caption{Overview of the proposed FSM-driven pipeline: synchronized events and tip-tilt angles are warped to compensate virtual ego-motion, then dynamic events are segmented and clustered for moving object detection.}
  \label{fig:pipeline}
\end{figure}

This section describes the real-time pipeline used to compensate FSM-induced virtual ego-motion and detect moving objects. As illustrated in Fig.~\ref{fig:pipeline}, events and synchronized tip-tilt FSM angles are collected in a short time window. The events are then warped using a nonlinear model that accounts for both rotational and translational components of the virtual ego-motion. After compensation, dynamic regions are extracted by linear dynamic-threshold segmentation on the time image, and moving objects are obtained with a lightweight simple-grid clustering algorithm.

\subsection{Event-FSM Data Association}
\label{sec:association}
Motion compensation is performed on events collected in a short time window of length $\delta t$. Let
\begin{equation}
\mathcal{E}_{\delta t}=\{e_k=(x_k,y_k,t_k,p_k)\mid t_0 \le t_k < t_0+\delta t\}
\label{eq:event_window}
\end{equation}
denote the events in the current window, where $(x_k,y_k)$ are pixel coordinates, $t_k$ is the timestamp, and $p_k\in\{+1,-1\}$ is the polarity.

Over the same interval, the FSM provides tip-tilt angle samples. Because raw mirror measurements can be noisy, the angles and their rates are smoothed with a constant-velocity Kalman filter before being used for warping. The filtered FSM state at time $t$ is written as
\begin{equation}
\mathbf{s}(t)=\big(\theta_x(t),\theta_y(t),\dot{\theta}_x(t),\dot{\theta}_y(t)\big).
\label{eq:fsm_state}
\end{equation}
Events and FSM states are then associated by timestamp. For the event window ending at time $t_0+\delta t$, we select the synchronized mirror state $\mathbf{s}(t)$ whose timestamp best matches the event time after a fixed camera-mirror time offset calibration. The associated state provides the tip-tilt angles and rates used by the nonlinear warping model in Section~\ref{sec:warping}.

\subsection{Nonlinear Event Warping}
\label{sec:warping}
After event-FSM data association, each event in the current time window is
warped to a common reference time to remove the virtual ego-motion induced by
the tip-tilt FSM. The procedure has two steps. First, the FSM-camera geometry
is modeled as a virtual camera whose pose depends on the measured mirror angle.
Second, that pose change is mapped to an image-plane event warp. The derivation
below is written for mirror rotation $\theta_y$ about the $y$-axis. The
$\theta_x$ case follows by the same construction about the $x$-axis. Treating
the two axes separately is valid because the FSM is a dual-axis tip-tilt mirror
with a single pivot point.

\subsubsection{Virtual-Camera Geometry}
\begin{figure}[t]
  \centering
  \begin{subfigure}[t]{0.48\linewidth}
    \centering
    \includegraphics[width=\linewidth]{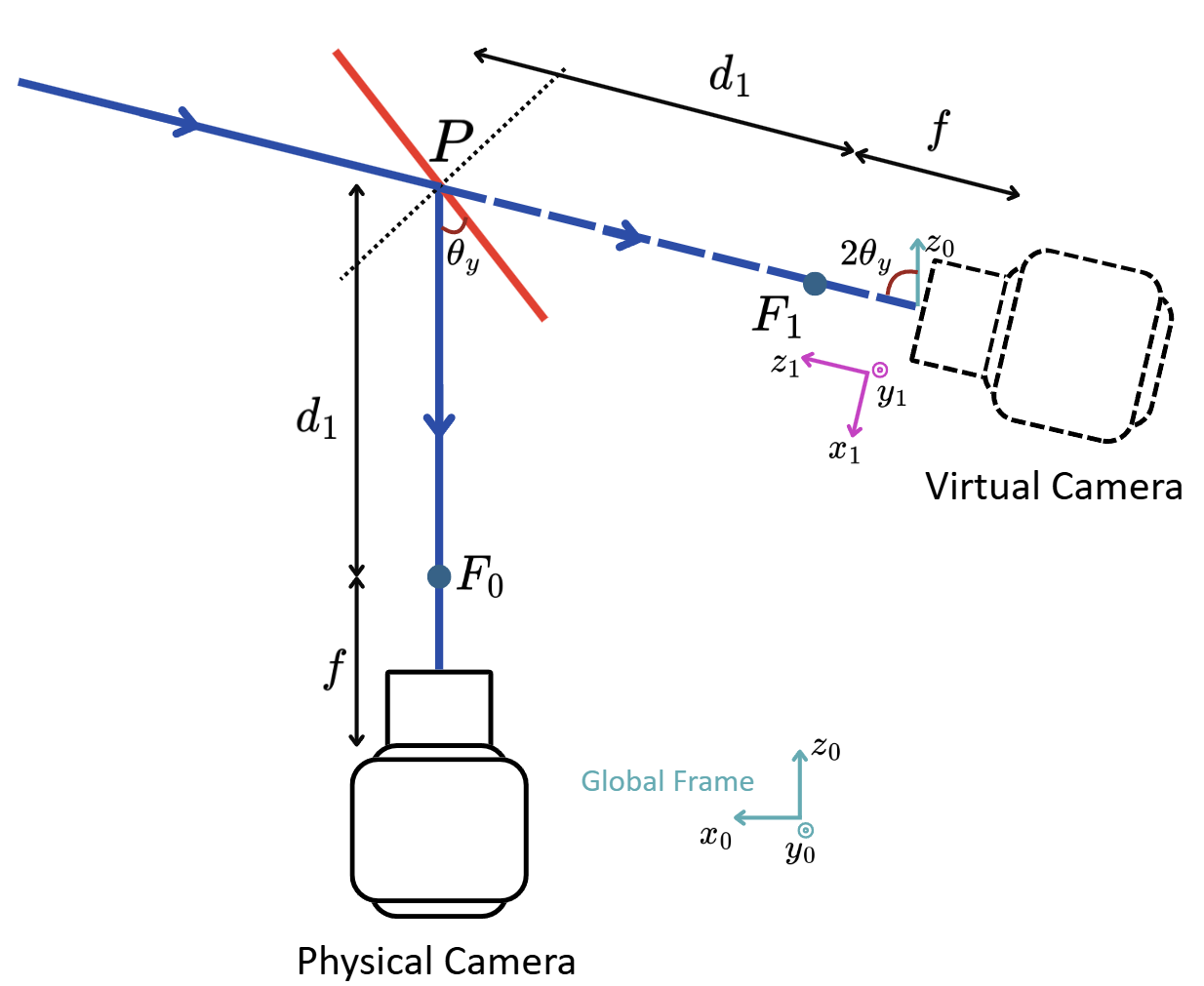}
    \caption{Virtual-camera geometry for FSM motion $\theta_y$.
    Frames $\{0\}$ and $\{1\}$ are at the physical and virtual sensors;
    $F_0$ and $F_1$ are the optical centers at distance $f$ from each sensor.
    The mirror pivots about $P$ with $|F_0P|=|F_1P|=d_1$, and $\theta_y=0$
    when the mirror is parallel to $z_0$. }
    \label{fig:geometry}
  \end{subfigure}
  \hfill
  \begin{subfigure}[t]{0.48\linewidth}
    \centering
    \includegraphics[width=\linewidth]{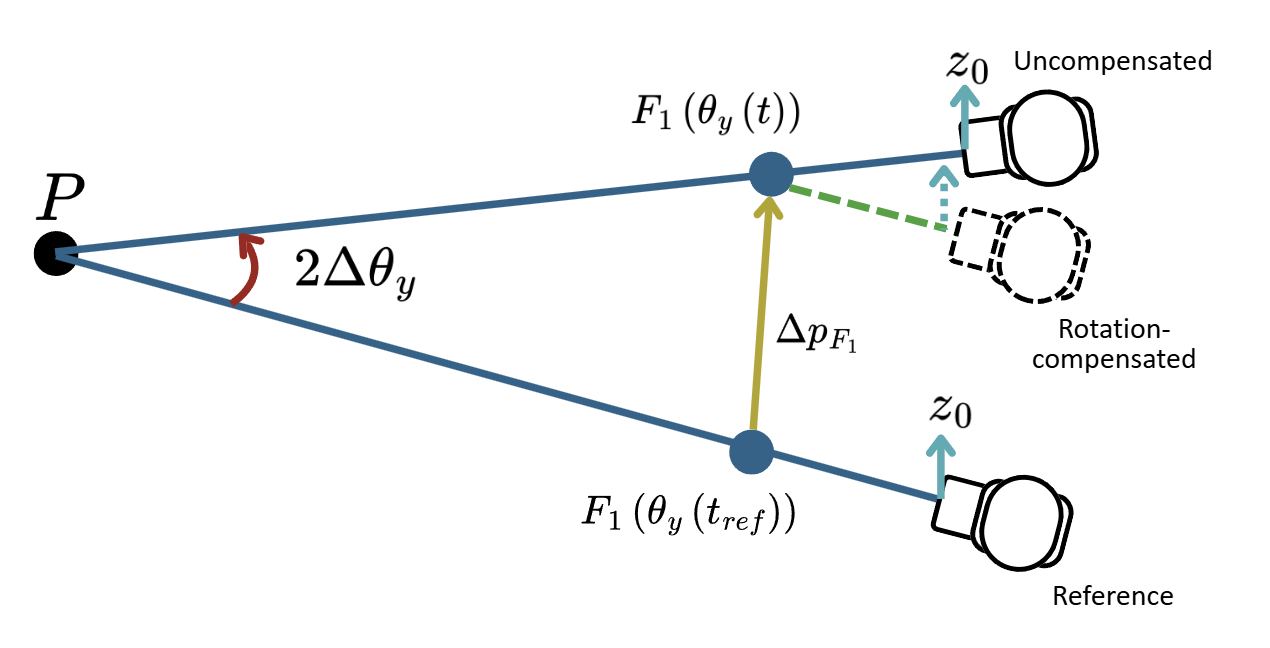}
    \caption{Rotational versus translational virtual ego-motion.
    Mirror rotation about $P$ changes the virtual optical axis by
    $2\Delta\theta_y$ and moves $F_1$ from
    $F_1\!\bigl(\theta_y(t_{\mathrm{ref}})\bigr)$ to
    $F_1\!\bigl(\theta_y(t)\bigr)$. Rotational compensation corrects
    orientation but leaves $\Delta\mathbf{p}_{_{F_1}}$, removed by
    translational compensation.}
    \label{fig:rot_trans}
  \end{subfigure}
  \caption{FSM virtual-camera model.
  (a)~Geometric definition of frames and angle $\theta_y$. Mirror reflection makes the virtual camera left-handed, so events are flipped about the image $y$-axis to restore a right-handed frame.
  (b)~Decomposition into rotational and translational ego-motion.}
  \label{fig:fsm_geometry}
\end{figure}

Fig.~\ref{fig:geometry} shows the optical layout used for this model. The
physical event camera is stationary. Frame $\{0\}$ is attached to the physical
camera with its origin at the sensor, and frame $\{1\}$ is attached to the
equivalent virtual camera with its origin at the virtual sensor. The optical
centers of the two cameras are $F_0$ and $F_1$, each at distance $f$ from its
sensor along the optical axis. The mirror pivots about a single point $P$.
Viewing the scene through the FSM is therefore equivalent to placing a virtual
camera in frame $\{1\}$ with optical center $F_1$. Reflection through the
mirror implies
\begin{equation}
|F_0P|=|F_1P|=d_1
\label{eq:d1}
\end{equation}
In frame $\{0\}$, with $z_0$ pointing from the sensor toward the mirror, both
$F_0$ and $P$ lie on the physical optical axis, at distances $f$ and $f+d_1$
from the sensor, respectively. Note that Frame $\{0\}$ uses a right-handed coordinate system, as shown in
Fig.~\ref{fig:geometry}.
Reflection in the mirror reverses handedness, so the virtual camera in
frame $\{1\}$ is left-handed.
For convenience, we flip all events about the image $y$-axis, which
restores a right-handed virtual frame and lets the subsequent warp use
the same right-handed convention as the physical camera.

The absolute mirror angle is defined so that $\theta_y=0$ when the mirror is
parallel to $z_0$ (Fig.~\ref{fig:geometry}). With this choice, a mirror
rotation $\theta_y$ produces a virtual-camera rotation $2\theta_y$ about $y_0$
because of reflection. The orientation of frame $\{1\}$ relative to frame
$\{0\}$ is
\begin{equation}
{}^{0}R_{1}=R_y(2\theta_y)
=
\begin{bmatrix}
\cos 2\theta_y & 0 & \sin 2\theta_y\\
0 & 1 & 0\\
-\sin 2\theta_y & 0 & \cos 2\theta_y
\end{bmatrix},
\label{eq:R01}
\end{equation}
and the virtual optical-axis direction in frame $\{0\}$ is
\begin{equation}
^{0}\mathbf{z}{_{1}}
={}^{0}R_{1}
\begin{bmatrix}0&0&1\end{bmatrix}^{\top}
=
\begin{bmatrix}\sin 2\theta_y&0&\cos 2\theta_y\end{bmatrix}^{\top}.
\label{eq:z1}
\end{equation}
The virtual optical center and
virtual sensor origin in frame $\{0\}$ are
\begin{equation}
{}^{0}\mathbf{p}_{_{F_1}}(\theta_y)
=
{}^{0}\mathbf{p}_{_{P}}
-
d_1\,{}^{0}\mathbf{z}_{_{1}}(\theta_y),
\label{eq:F1}
\end{equation}
\begin{equation}
{}^{0}\mathbf{p}_{_{O_1}}(\theta_y)
=
{}^{0}\mathbf{p}_{_{F_1}}(\theta_y)
-
f\,{}^{0}\mathbf{z}_{_{1}}(\theta_y)
=
{}^{0}\mathbf{p}_{_{P}}
-
(f+d_1)\,{}^{0}\mathbf{z}_{_{1}}(\theta_y).
\label{eq:O1}
\end{equation}
As $\theta_y$ changes, \eqref{eq:R01} updates the virtual-camera orientation,
while $F_1$ and the virtual sensor move on circles centered at $P$. The first
effect is the rotational part of the virtual ego-motion. The second is the
translational part. The next subsections convert these two effects into an
event warp on the image plane.

\subsubsection{Rotational Motion Compensation}
\begin{figure}[t]
  \centering
  \begin{subfigure}[t]{0.48\linewidth}
    \centering
    \includegraphics[width=\linewidth]{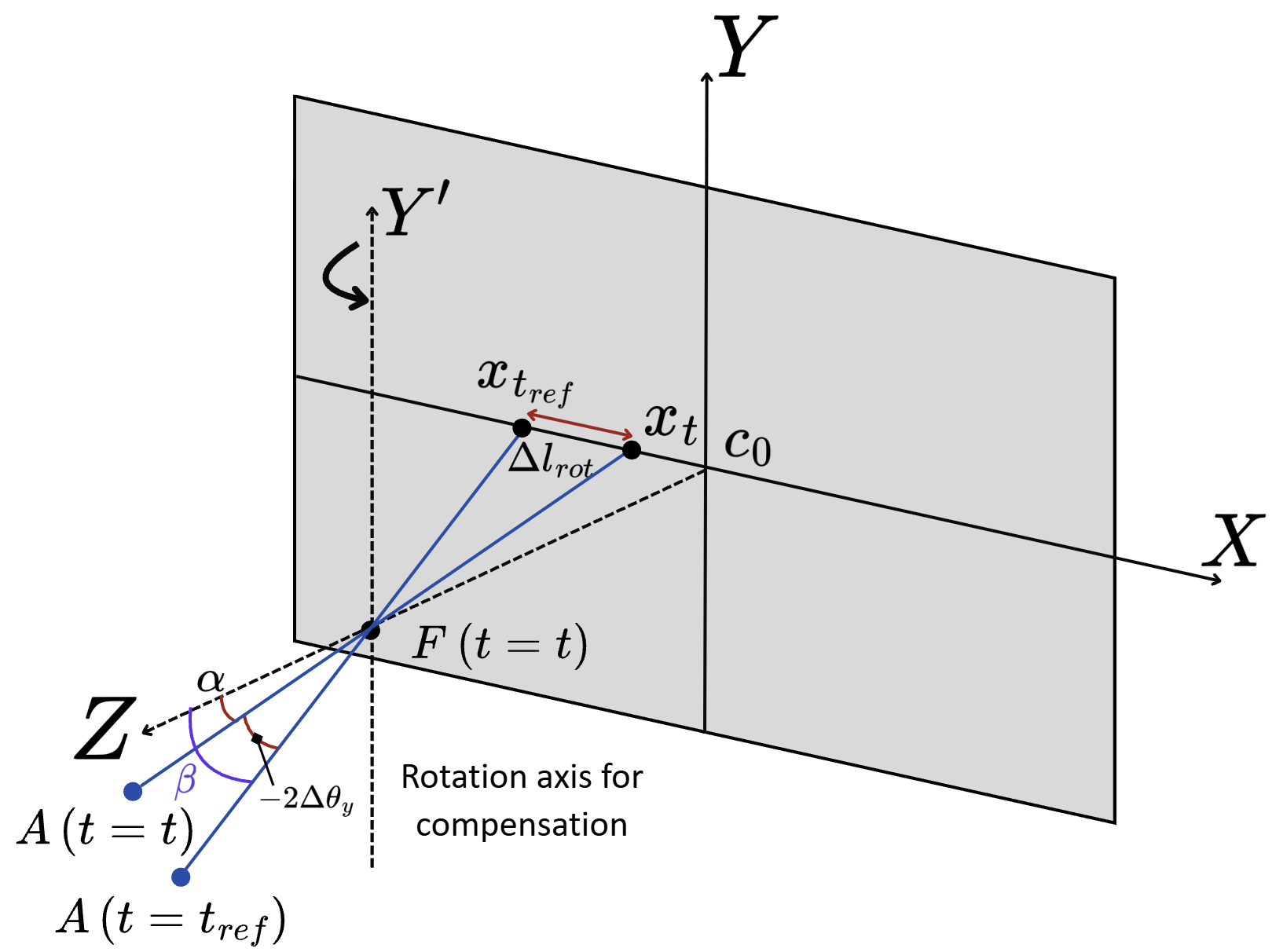}
    \caption{Rotational motion compensation.
    Within a time window, $t_{\mathrm{ref}}$ is the reference time and $t$ is the
    event time. The FSM rotates by $\Delta\theta_y$ between $t_{\mathrm{ref}}$ and
    $t$, so the virtual optical axis changes by $2\Delta\theta_y$. For a static
    scene point $A$, an event observed at $x_t$ is warped to
    $x_{t_{\mathrm{ref}}}$ by undoing this rotation about the optical center $F$,
    giving the image-plane shift $\Delta l_{\mathrm{rot}}$.}
    \label{fig:rot}
  \end{subfigure}
  \hfill
  \begin{subfigure}[t]{0.48\linewidth}
    \centering
    \includegraphics[width=\linewidth]{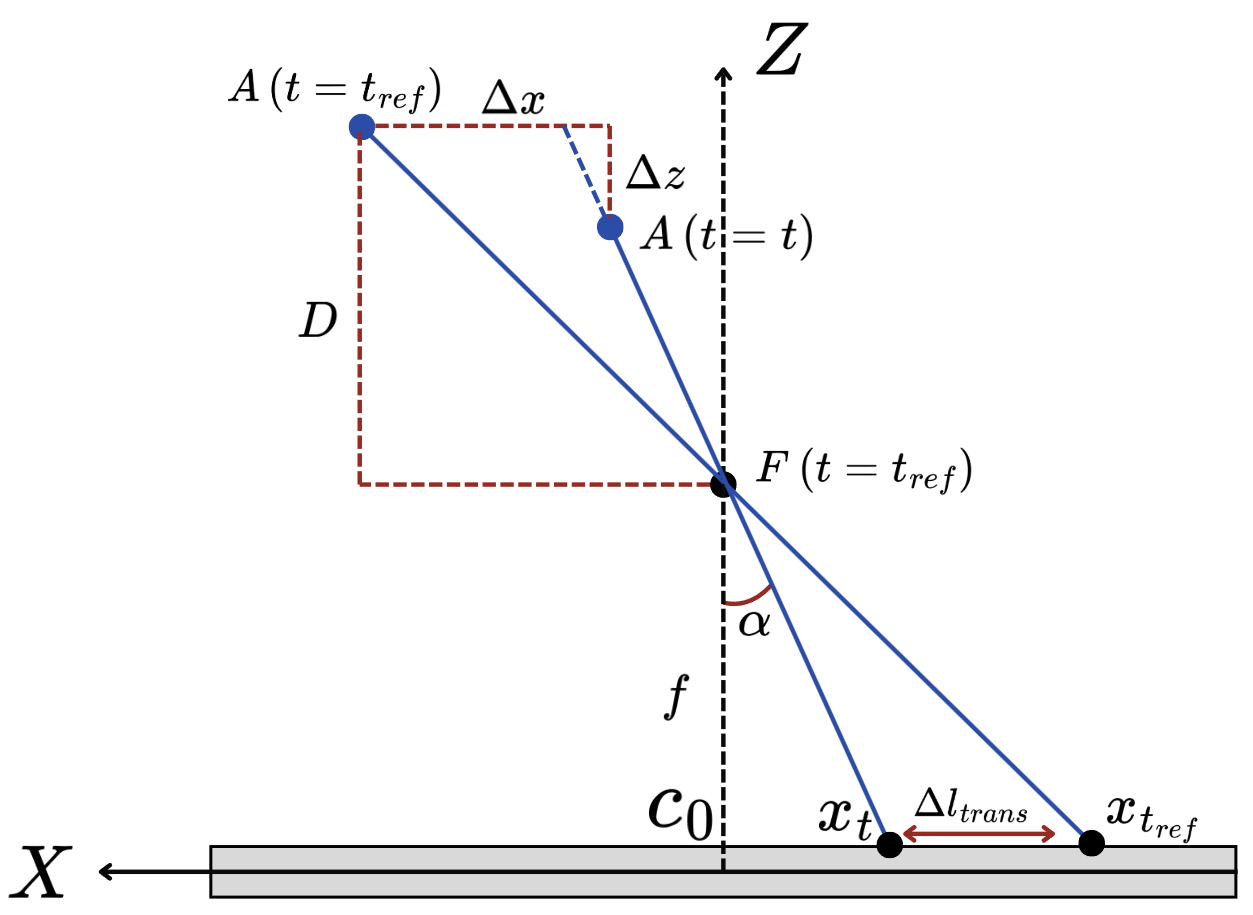}
    \caption{Translational motion compensation.
     The FSM rotation
    $\Delta\theta_y$ between $t_{\mathrm{ref}}$ and $t$ shifts the optical center by $(\Delta X,\Delta Z)$, where $D$
    is the distance from the optical center to the static scene point $A$. For the
    same point $A$, the rotation-corrected event at $x_t$ is warped to
    $x_{t_{\mathrm{ref}}}$ by undoing this translation of the optical center $F$,
giving the image-plane shift $\Delta l_{\mathrm{trans}}$.}
    \label{fig:trans}
  \end{subfigure}
    \caption{Image-plane effect of the two compensation stages.
    For notational convenience, the focal length $f$, the depth $D$, and the
    relative displacements $(\Delta X,\Delta Z)$ are expressed in pixel units
    (equivalently, the corresponding metric quantities divided by the pixel pitch
    $w$).}
    \label{fig:comp_rot_trans}
\end{figure}

We first remove the rotational component of the virtual ego-motion.
Fig.~\ref{fig:rot} illustrates the geometry in the $x$-$z$ plane.
Within a time window, $t_{\mathrm{ref}}$ is the reference time and $t$ is the
event time. Let $c_0=(c_x,c_y)^{\top}$ be the principal point on the sensor.
For a static scene point $A$, an event is observed at pixel location $x_t$ at
time $t$. Under the pinhole model, the corresponding incidence angle in the
$x$-$z$ plane is
\begin{equation}
\alpha_x=\tan^{-1}\!\left(\frac{x_t-c_x}{f}\right).
\label{eq:alpha}
\end{equation}
Let $\Delta\theta_y$ be the FSM rotation about $y_0$ between $t_{\mathrm{ref}}$
and $t$. Because reflection doubles the steering angle, the virtual optical
axis changes by $2\Delta\theta_y$, and the compensated incidence angle is
\begin{equation}
\beta_x=\alpha_x-2\Delta\theta_y.
\label{eq:beta}
\end{equation}
The event is warped to the reference location
\begin{equation}
x_{t_{\mathrm{ref}}}
= x^{\mathrm{rot}} =
f\tan(\beta_x)+c_x
\label{eq:rot_warp}
\end{equation}
by undoing this rotation about the optical center $F$. The image-plane shift
removed by rotational compensation is
\begin{equation}
\Delta l_{\mathrm{rot}}
=
x_t-x_{t_{\mathrm{ref}}}
=
x_t - f\tan(\tan^{-1}\!\left(\frac{x_t-c_x}{f}\right) - 2\Delta\theta_y ).
\label{eq:dl_rot}
\end{equation}
For this $\theta_y$-only derivation, the $y$ coordinate is left unchanged. The
$\theta_x$ case follows in the same way for $\alpha_y$ and $y_{t_{\mathrm{ref}}}$.
A linear pixel-shift model, as used in early IMU-aided event
stabilization~\cite{delbruck}, approximates the image displacement as
proportional to the rotation angle and becomes inaccurate under larger
rotations and for events away from the image center. Following the nonlinear
formulation in~\cite{imu}, we therefore use the $\tan^{-1}$ and $\tan$ mapping in
\eqref{eq:alpha}-\eqref{eq:rot_warp}.

\subsubsection{Translational Motion Compensation}
We next remove the translational component of the virtual ego-motion.
The rotational warp corrects only orientation about $F_1$ and does not restore
the position of $F_1$. As illustrated in Fig.~\ref{fig:rot_trans}, after
orientation correction the camera orientation at time $t$ matches the
reference at $t_{\mathrm{ref}}$, but a translation of the optical center remains
because the mirror rotates about the fixed pivot $P$. Relative to the window
reference time, the virtual optical center moves from
${}^{0}\mathbf{p}_{_{F_1}}\!\bigl(\theta_y(t_{\mathrm{ref}})\bigr)$ to
${}^{0}\mathbf{p}_{_{F_1}}\!\bigl(\theta_y(t)\bigr)$ according to
\eqref{eq:F1}. This residual displacement,
\begin{equation}
\Delta\mathbf{p}_{_{F_1}}
=
{}^{0}\mathbf{p}_{_{F_1}}\!\bigl(\theta_y(t)\bigr)
-
{}^{0}\mathbf{p}_{_{F_1}}\!\bigl(\theta_y(t_{\mathrm{ref}})\bigr),
\label{eq:dpF1}
\end{equation}
is the translational component of the virtual ego-motion.

Fig.~\ref{fig:trans} shows the same effect in the $x$-$z$ plane of the
orientation-corrected frame. Within a time window, $t_{\mathrm{ref}}$ is the
reference time and $t$ is the event time. Let $c_0=(c_x,c_y)^{\top}$ be the
principal point on the sensor. Because of \eqref{eq:dpF1}, the relative pose
between the optical center and a static scene point $A$ changes by
$(\Delta X,\Delta Z)$ between $t_{\mathrm{ref}}$ and $t$, where $D$ is the
distance from the optical center to $A$ at $t_{\mathrm{ref}}$. For the same
point $A$, let $x_t$ denote the event location after rotational compensation,
i.e., $x_t \equiv x^{\mathrm{rot}}$ from \eqref{eq:rot_warp}. Under the
pinhole model, the incidence angle $\alpha$ satisfies
\begin{equation}
\tan\alpha
=
\frac{x_t-c_x}{f}
=
\frac{\Delta X-(D/f)\,\Delta l_{\mathrm{trans}}}{\Delta Z},
\label{eq:tan_alpha_trans}
\end{equation}
where $\Delta l_{\mathrm{trans}}$ is the image-plane shift from
$x_{t_{\mathrm{ref}}}$ to $x_t$. Rearranging \eqref{eq:tan_alpha_trans} gives
\begin{equation}
\Delta l_{\mathrm{trans}}
=
\frac{f}{D}\Delta X
-
\frac{(x_t-c_x)}{D}\Delta Z.
\label{eq:dl_trans}
\end{equation}
The event is then warped to the
reference location by removing this shift,
\begin{equation}
x_{t_{\mathrm{ref}}}
=
x_t-\Delta l_{\mathrm{trans}}.
\label{eq:trans_warp}
\end{equation}
After rotational compensation, the same correction is applied to the
orientation-corrected coordinate,
\begin{equation}
x'
=
x^{\mathrm{rot}}-\Delta l_{\mathrm{trans}}.
\label{eq:full_warp}
\end{equation}

\subsection{Dynamic-Threshold Segmentation}
\label{sec:segmentation}
Applying \eqref{eq:rot_warp} and \eqref{eq:trans_warp} to all events in the
window aligns events from the static background into sharp edges, whereas
events from independently moving objects remain misaligned and appear blurred.
We separate the two using compensated event timestamps. Our segmentation stage
is influenced by the time-image formulation of Mitrokhin et al.~\cite{mitrokhin2018},
while the rate-adaptive decision threshold follows the sensor-aided design
of Zhao et al.~\cite{imu}.

Let $\mathcal{E}'=\{e'_k\}$ be the compensated events in the current window,
with $e'_k=(x'_k,y'_k,t_k,p_k)$. Following~\cite{mitrokhin2018}, the image
plane is discretized into cells $(i,j)$, and the compensated events are
accumulated into a count image $I$ and a time image $T$. For each cell,
$I_{ij}=|\{e'_k:x'_k=i,\,y'_k=j\}|$ and, if $I_{ij}>0$,
\begin{equation}
T_{ij}=\frac{1}{I_{ij}}\sum_{e'_k\in(i,j)}t_k,\qquad
\bar{T}_{ij}=\frac{T_{ij}-\mu_T}{\delta t},
\label{eq:time_norm}
\end{equation}
where $\mu_T$ is the mean of $T$ over valid cells and $\delta t$ is the window
length. As in~\cite{mitrokhin2018}, $\bar{T}_{ij}$ measures local timestamp
inconsistency after ego-motion compensation and is used to identify
independently moving structure. After normalization, a median filter is applied to $\bar{T}$ to suppress
isolated noisy cells before thresholding.
A median filter is preferred here because it removes these outliers while
preserving the edges of independently moving regions better than linear
smoothing.
A cell is labeled dynamic if $\bar{T}_{ij}>\lambda$ and static otherwise. Unlike
the fixed-confidence rule in~\cite{mitrokhin2018}, we adopt the adaptive
threshold of~\cite{imu},
\begin{equation}
\lambda=a\|\omega\|+b,
\label{eq:lambda}
\end{equation}
where $\omega$ is obtained from the synchronized FSM tip-tilt measurements
(including the reflection factor), and $a,b$ are scalars tuned on real data.
Events on dynamic cells are kept for clustering while static events are discarded.

\subsection{Moving Object Clustering}
\label{sec:clustering}
Residual dynamic events are clustered with a lightweight grid-based method:
the image is divided into cells of size $\varepsilon\times\varepsilon$, and
cells with at least $N_{\min}$ events form object hypotheses (neighboring
cells may be merged). This procedure runs in $\mathcal{O}(N+C)$ time for
$N$ events and $C$ cells, which is cheaper than DBSCAN's typical
$\mathcal{O}(N\log N)$ and worst-case $\mathcal{O}(N^2)$
cost~\cite{imu}. The trade-off is that purely spatial grid clustering cannot separate nearby
objects by motion direction. A feasible fix is to estimate local optical flow on the residual events and split clusters whose flow directions disagree~\cite{imu}, at the cost of higher
computation. 

\begin{figure}[tb]
  \centering
  \begin{subfigure}[t]{0.49\linewidth}
    \centering
    \includegraphics[width=\linewidth]{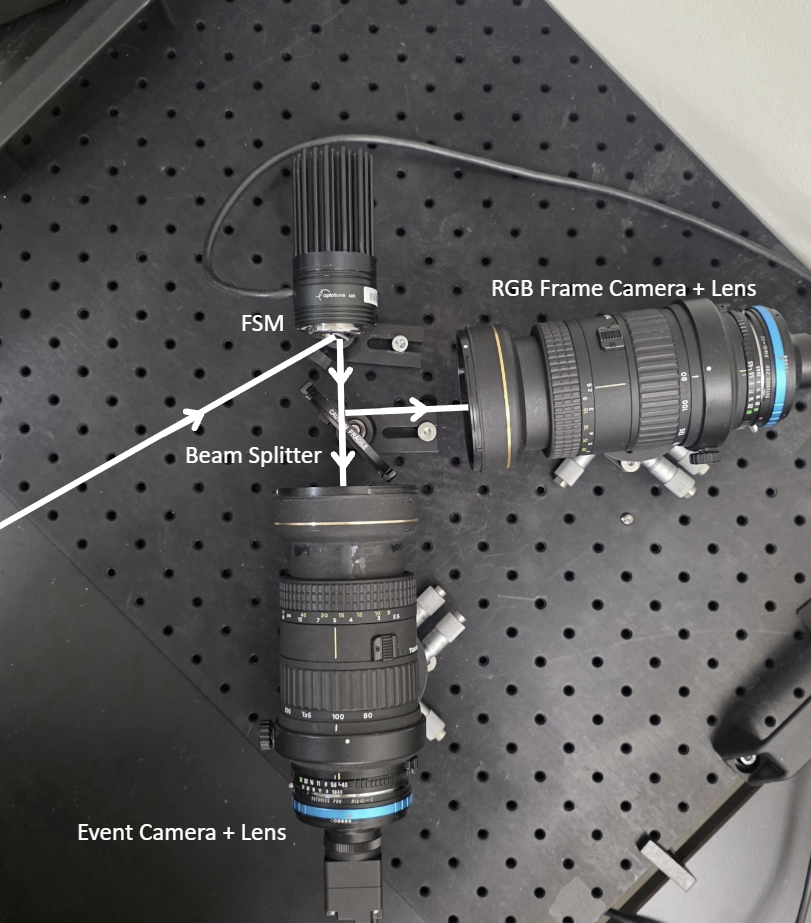}
    \caption{}
    \label{fig:experiment_a}
  \end{subfigure}
  \hfill
  \begin{subfigure}[t]{0.49\linewidth}
    \centering
    \includegraphics[width=\linewidth]{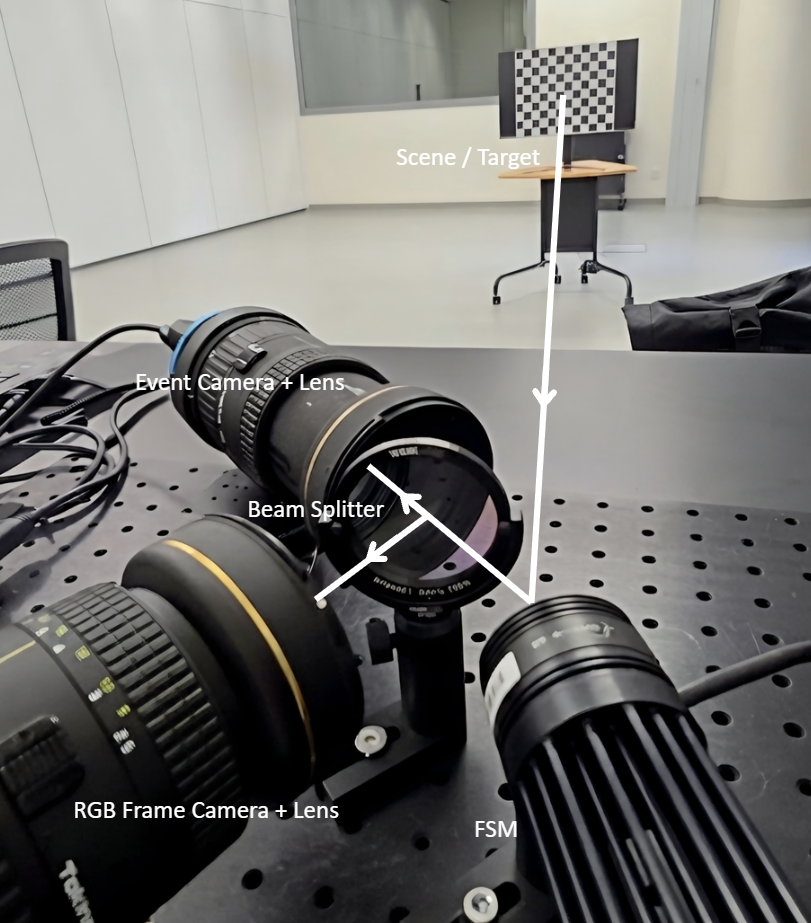}
    \caption{}
    \label{fig:experiment_b}
  \end{subfigure}
  \caption{Experimental optical setup.
  (a)~Optical path with FSM, beam splitter, event camera, and RGB camera.
  (b)~Full setup with the scene target.
  Both cameras are stationary while the FSM provides active line-of-sight
  steering.}
  \label{fig:experiment}
\end{figure}

\section{Experiments and Results}
\label{sec:experiments}
We evaluate the proposed FSM-driven pipeline on indoor sequences recorded with
our event camera and tip-tilt FSM. The subsections below cover the hardware
setup, compensation quality, segmentation and detection, and runtime.

\subsection{Experimental Setup}
\label{sec:setup}
The optical layout follows Fig.~\ref{fig:experiment_a}. We use a CenturyArks
SilkyEvCam (VGA) event camera ($640\times480$, Prophesee sensor, pixel pitch
$15\,\mu\mathrm{m}$) and an Optotune MR-15-30 dual-axis tip-tilt FSM with a
single pivot. The FSM has a $15\,\mathrm{mm}$ mirror diameter, a mechanical
tilt range of $\pm25^{\circ}$ on each axis (up to $\pm50^{\circ}$ optical
deflection), and an onboard position sensor with $22\,\mu\mathrm{rad}$
resolution. A Tokina AT-X $80$--$400\,\mathrm{mm}$ $f/4.5$--$5.6$~D zoom lens is mounted on the event camera to allow long-range viewing with adjustable focal length
and manual focus. The pipeline runs in real time on a PC with an Intel Core~i9-14900HX CPU
(24~cores / 32~threads, up to $5.8\,\mathrm{GHz}$).

We record sequences under slow, moderate, and fast FSM motion, and under
low and medium ambient light. These data support two evaluations: motion
compensation and moving object detection. In each experiment, all methods
are compared on the same recordings using identical accumulated event windows.

\subsection{Motion Compensation Results}
\label{sec:res_comp}
\begin{figure}[t]
  \centering
  \includegraphics[width=\columnwidth]{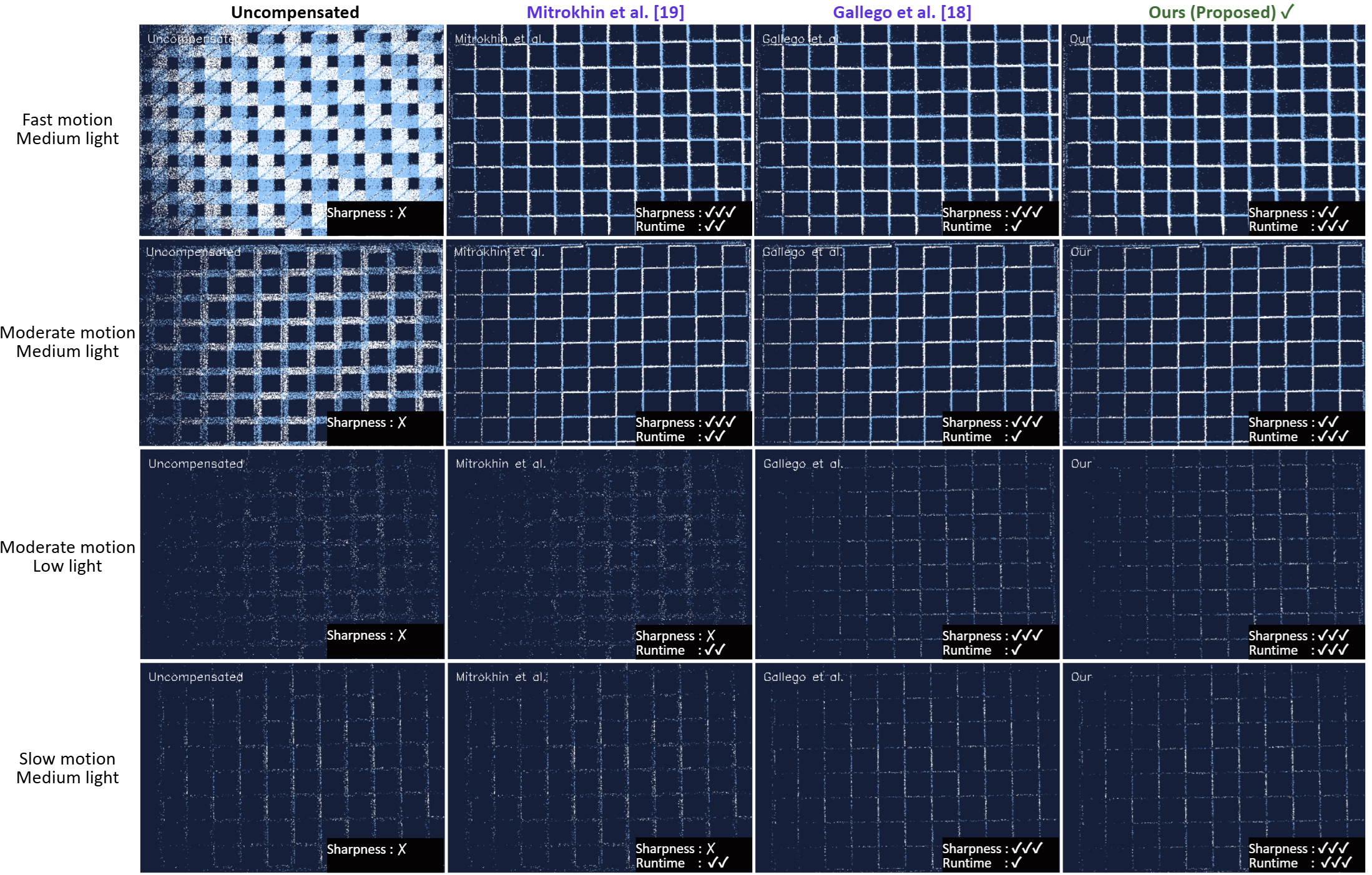}

    \caption{Qualitative motion compensation results on a static black-and-white chessboard pattern. Columns (left to right): uncompensated events,
    Mitrokhin~et~al.~\cite{mitrokhin2018}, Gallego~et~al.~\cite{ms4},
    and the proposed FSM warp.
    Rows (top to bottom): fast FSM motion under medium ambient light;
    moderate FSM motion under medium ambient light;
    moderate FSM motion under low ambient light;
    and slow FSM motion under medium ambient light.}
    \label{fig:comp_qual}
\end{figure}

We compare our method against two event-only iterative baselines that estimate ego-motion
by maximizing event-image sharpness after warping~\cite{mitrokhin2018,ms4}.
All methods use a $100\,\mathrm{ms}$ accumulated event window. As shown in
Fig.~\ref{fig:experiment_b}, we place a static chessboard about $5\,\mathrm{m}$
from the mirror. For these experiments we operate at a focal length of $100\,\mathrm{mm}$. The high-contrast grid induces events over the full sensor under FSM motion,
which enables a reliable assessment of motion compensation quality, as shown
in Fig.~\ref{fig:comp_qual}. We test three FSM speeds under medium and low ambient light.
In each case, the two tip-tilt axes move independently at about
$0.341^{\circ}/\mathrm{s}$ (slow), $0.682^{\circ}/\mathrm{s}$ (moderate),
or $1.360^{\circ}/\mathrm{s}$ (fast), equivalent to an object moving across
the camera at about $79$, $159$, and $316\,\mathrm{px}/\mathrm{s}$,
respectively.

After warping, events in each window are accumulated into a count image
$\mathcal{I}$, also called the image of warped events (IWE), where
$\mathcal{I}_{ij}$ is the number of events at pixel $(i,j)$.
Following~\cite{imu}, we use pixel-event density to measure compensation
quality,
\begin{equation}
  D_{\delta t}
  =
  \frac{\sum_{i,j}\mathcal{I}_{ij}}{\sum_{i,j}p_{ij}},
  \label{eq:density}
\end{equation}
where $\sum_{i,j}\mathcal{I}_{ij}$ is the total number of events and
$p_{ij}=1$ if pixel $(i,j)$ receives at least one event and $0$ otherwise.
If events concentrate on fewer pixels, $D_{\delta t}$ increases, which
indicates a sharper IWE.
We also report the variance of $\mathcal{I}$,
\begin{equation}
  \mathrm{Var}(\mathcal{I})
  =
  \frac{1}{HW}
  \sum_{i,j}
  \bigl(\mathcal{I}_{ij}-\bar{\mathcal{I}}\bigr)^{2},
  \label{eq:iwe_var}
\end{equation}
where $H$ and $W$ are the image height and width, and
$\bar{\mathcal{I}}$ is the mean of $\mathcal{I}$.
A larger variance means stronger contrast after warping.

Table~\ref{tab:mc} summarizes the quantitative results. Higher pixel-event density and IWE variance indicate better alignment, and lower runtime is preferred. For~\cite{mitrokhin2018,ms4}, the reported time is the duration required for the density to stabilize within a threshold $\varepsilon$. For the proposed method, the time is that of the closed-form FSM warp. Under moderate motion and medium light, our density ($2.797$) is close
to~\cite{mitrokhin2018} ($2.861$) and~\cite{ms4} ($2.853$), with similar
IWE variance.
Under fast motion, the two iterative methods reach a higher density,
but the proposed warp stays sharp in Fig.~\ref{fig:comp_qual} and finishes
in $13.05\,\mathrm{ms}$, compared with $59.91\,\mathrm{ms}$
for~\cite{mitrokhin2018} and $689.73\,\mathrm{ms}$ for~\cite{ms4}.
Under low light and slow motion,~\cite{mitrokhin2018} does not improve on
the uncompensated events, while~\cite{ms4} and our method still sharpen
the IWE.
At slow motion, our density ($1.127$) is slightly above~\cite{ms4}
($1.126$).
In every condition, the FSM warp is the fastest, because the tip-tilt
motion is measured and no iterative search is needed.

\begin{figure}[t]
  \centering
  \includegraphics[width=\columnwidth]{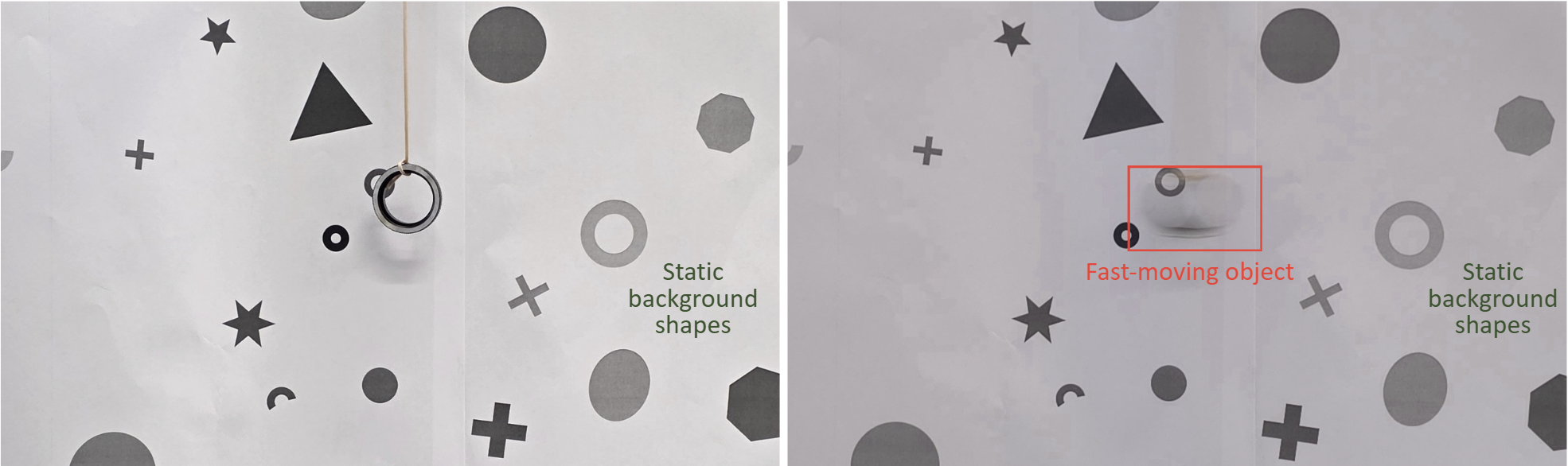}\\[0.35em]
  \includegraphics[width=\columnwidth]{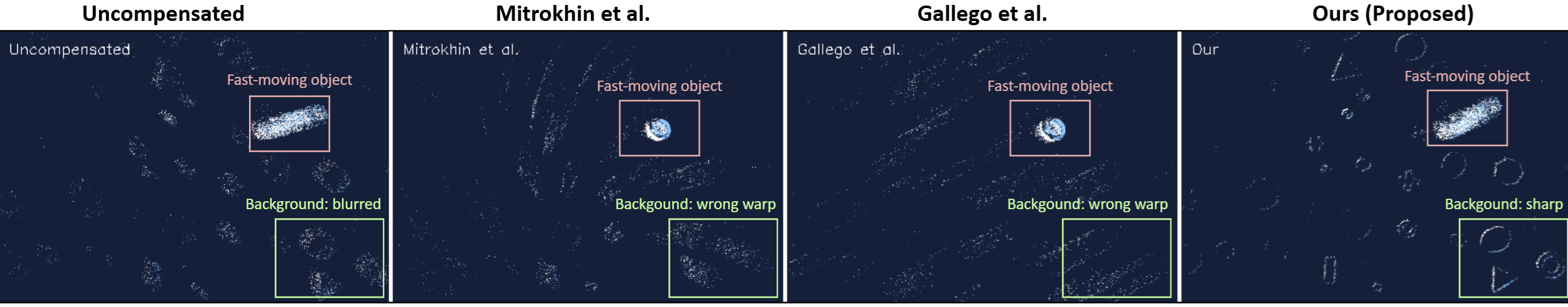}
  \caption{Motion compensation with slow FSM motion and a fast-moving object
  ($100\,\mathrm{ms}$ window).
  Top: RGB view of the scene, showing the static background shapes and the
  fast-moving object.
  Bottom (left to right): Uncompensated,~\cite{mitrokhin2018},~\cite{ms4},
  and Ours.
  Compare the static background shapes and the fast-moving object:
  uncompensated events show a blurred background;
  the event-only methods warp the background incorrectly;
  the proposed FSM warp keeps the static shapes sharp and leaves the
  independently moving object as residual events.}
  \label{fig:comp_mixed}
\end{figure}

Fig.~\ref{fig:comp_mixed} shows a dynamic scene under slow FSM motion.
A fast-moving circular object of diameter $3\,\mathrm{cm}$ is observed against
a sparse static background, placed about
$5\,\mathrm{m}$ from the mirror.
The optical setup is the same as in  Fig.~\ref{fig:experiment}.
The mirror produces relatively few background events, while the object
moves quickly and dominates the event stream.
In this case,~\cite{mitrokhin2018} and~\cite{ms4} estimate an incorrect
ego-motion and warp the background wrongly. However, in the proposed method, the static shapes
remain sharp and the moving object stays visible as residual events.

\begin{table}[tb]
  \centering
    \caption{Motion Compensation Comparison:
Pixel-Event Density, IWE Variance, and Runtime for
Uncompensated Events,~\cite{mitrokhin2018},~\cite{ms4}, and the Proposed
FSM Warp (Ours) under Different FSM Motion and Lighting Conditions.}
\label{tab:mc}
  \label{tab:mc}
  \setlength{\tabcolsep}{3pt}
  \renewcommand{\arraystretch}{1.15}
  {\footnotesize
  \begin{tabular}{|p{2.5cm}|l|c|c|c|c|}
    \hline
    Condition & Method & Events & Dens. & IWE var. & Time (ms) \\
    \hline
    \multirow{4}{2.2cm}{\shortstack[l]{Fast motion\\Medium light}}
      & Uncomp. & \multirow{4}{*}{385\,665} & 1.923 & -- & -- \\
    \cline{2-2} \cline{4-6}
      & \cite{mitrokhin2018} & & 7.211 & 14.165 & 59.91 \\
    \cline{2-2} \cline{4-6}
      & \cite{ms4} & & \textbf{7.213} & \textbf{14.163} & 689.73 \\
    \cline{2-2} \cline{4-6}
      & Ours & & 6.328 & 11.759 & \textbf{13.05} \\
    \hline
    \multirow{4}{2.2cm}{\shortstack[l]{Moderate motion\\Medium light}}
      & Uncomp. & \multirow{4}{*}{93\,435} & 1.287 & -- & -- \\
    \cline{2-2} \cline{4-6}
      & \cite{mitrokhin2018} & & \textbf{2.861} & \textbf{1.225} & 10.73 \\
    \cline{2-2} \cline{4-6}
      & \cite{ms4} & & 2.853 & 1.223 & 173.72 \\
    \cline{2-2} \cline{4-6}
      & Ours & & 2.797 & 1.208 & \textbf{3.30} \\
    \hline
    \multirow{4}{2.2cm}{\shortstack[l]{Moderate motion\\Low light}}
      & Uncomp. & \multirow{4}{*}{6\,515} & 1.014 & -- & -- \\
    \cline{2-2} \cline{4-6}
      & \cite{mitrokhin2018}$^\dagger$ & & 1.014 & 0.021 & 1.05 \\
    \cline{2-2} \cline{4-6}
      & \cite{ms4} & & \textbf{1.136} & \textbf{0.026} & 13.35 \\
    \cline{2-2} \cline{4-6}
      & Ours & & 1.124 & \textbf{0.026} & \textbf{0.23} \\
    \hline
    \multirow{4}{2.2cm}{\shortstack[l]{Slow motion\\Medium light}}
      & Uncomp. & \multirow{4}{*}{6\,380} & 1.031 & -- & -- \\
    \cline{2-2} \cline{4-6}
      & \cite{mitrokhin2018}$^\dagger$ & & 1.031 & 0.022 & 1.04 \\
    \cline{2-2} \cline{4-6}
      & \cite{ms4} & & 1.126 & \textbf{0.026} & 96.42 \\
    \cline{2-2} \cline{4-6}
      & Ours & & \textbf{1.127} & \textbf{0.026} & \textbf{0.20} \\
    \hline
  \end{tabular}}
\end{table}

\subsection{Moving Object Detection Results}
\label{sec:res_det}

We further evaluate detection on an indoor scene with two independently
moving circular objects and a cluttered static background.
For these experiments we operate at a focal length of $80\,\mathrm{mm}$.
The objects move at about $3.75\,\mathrm{m/s}$
(about $2857\,\mathrm{px/s}$ on the image plane)
and are placed about $7\,\mathrm{m}$ from the mirror.
The FSM moves at about $1.36^{\circ}/\mathrm{s}$ about both tip-tilt axes
(about $253\,\mathrm{px/s}$ on the image plane in each axis),
and events are processed in $50\,\mathrm{ms}$ windows.

A spatio-temporal filter removes isolated noise before compensation.
After warping, a normalized time image~\eqref{eq:time_norm} is formed
and segmented with the rate-adaptive threshold of
Zhao~\etal~\cite{imu}, with $\omega$ taken from
the FSM tip-tilt measurements. A median filter then reduces salt-and-pepper noise while keeping object contours, and simple-grid clustering groups the residual dynamic events.

\begin{figure}[t]
  \centering
  \includegraphics[width=\columnwidth]{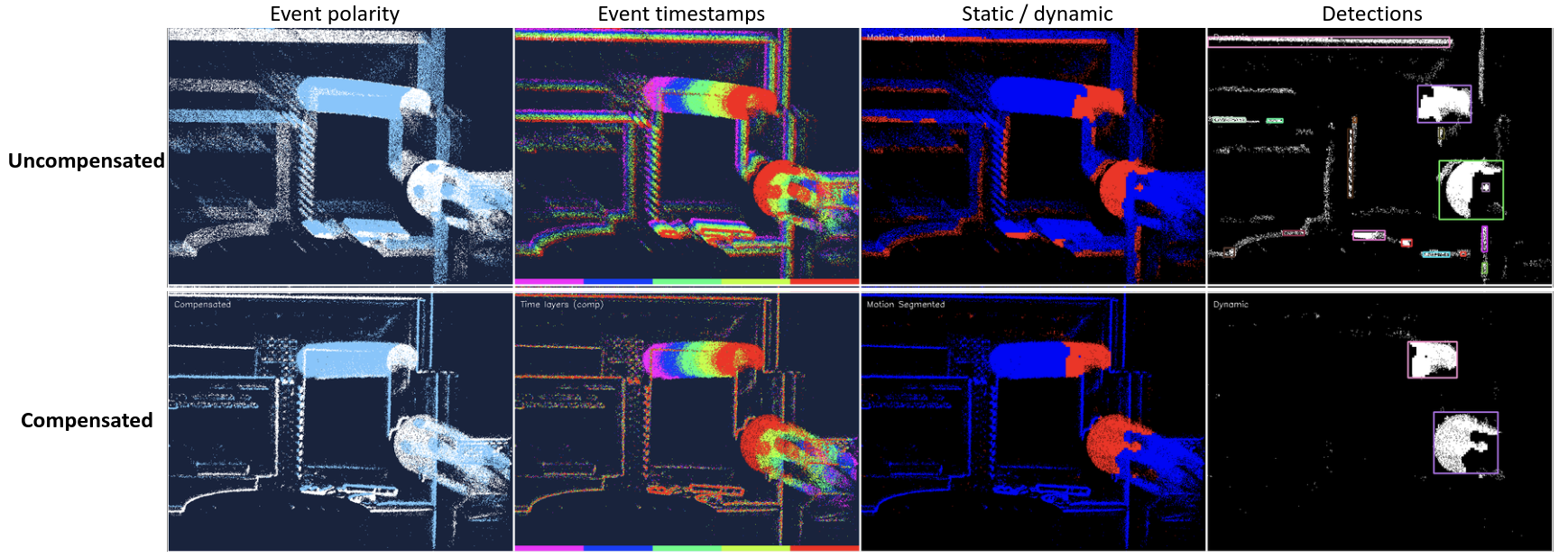}
  \caption{Qualitative moving object detection under moderate FSM motion
  ($50\,\mathrm{ms}$ window).
  Columns (left to right): event image with polarity; events layered by
  timestamp (red is latest, purple is oldest); static/dynamic segmentation (red is dynamic, blue is static);
  and clustering result.
  Top row: without motion compensation; many background edges remain
  dynamic and produce false detections.
  Bottom row: after the proposed FSM warp with the same thresholding and
  clustering; static structure is largely suppressed and the two moving
  objects are detected cleanly.}
  \label{fig:detection}
\end{figure}

Fig.~\ref{fig:detection} compares the uncompensated and compensated
results under the same thresholding and clustering.
Without compensation, many background edges remain and cause false
detections. After FSM warping, the background is clearer and the two moving objects are detected more reliably.
To quantify background leakage, let $N_{\mathrm{bg}}^{\mathrm{dyn}}$ be the
number of background events wrongly labeled as dynamic in a window.
The improvement after compensation is
\begin{equation}
\eta
=
1
-
\frac{
N_{\mathrm{bg}}^{\mathrm{dyn,cmp}}
}{
N_{\mathrm{bg}}^{\mathrm{dyn,unc}}
},
\label{eq:bg_reduce}
\end{equation}
where the superscripts $\mathrm{unc}$ and $\mathrm{cmp}$ denote the
uncompensated and FSM-compensated results under the same thresholding.
On this sequence, background events wrongly labeled as dynamic are reduced by
about $95\%$ after compensation compared with the uncompensated case.
This gain is especially clear when the FSM moves faster, because uncompensated
background motion produces more false dynamic labels.

On the frame in Fig.~\ref{fig:detection}, the full pipeline processes
$169{,}425$ events in a $50\,\mathrm{ms}$ window in $10.95\,\mathrm{ms}$.
Runtime scales with the number of events in the window.
Compared with other frames in the sequence, this frame has a much higher event count, including a dense static background and moving objects. On this sequence the pipeline often finishes in under $10\,\mathrm{ms}$,
which shows that it can run at $100\,\mathrm{Hz}$ with a $50\,\mathrm{ms}$
rolling window.
A shorter window lowers the compute load, but may not provide enough
events for stable compensation and detection.

There are still some cases where detection may fail.
When the relative motion between the virtual camera and a moving object
is small, few dynamic events are generated, so the target may be only
partly recovered after filtering.
Under very low ambient light, the signal-to-noise ratio drops and some
background events can still pass the threshold.
Simple-grid clustering may also merge nearby objects that fall in the
same spatial bin, as noted in Section~\ref{sec:clustering}. 

Although our experiments are conducted indoors, outdoor long-range use raises
several challenges.
A single-depth translational warp leaves parallax residuals between near and
far structure, and illumination changes generate events that FSM tip-tilt
motion cannot explain.
At high focal length, small calibration or synchronization errors also map to
large pixel shifts. Outdoor validation under these conditions remains future work.

\subsection{Ablation: Rotational and Translational Compensation}
\label{sec:ablation}
We ablate the warp on static FSM sequences by comparing uncompensated events,
rotation-only compensation, and full rotational plus translational
compensation.
Table~\ref{tab:ablation} reports pixel-event density and IWE variance.
Rotation gives most of the improvement over the uncompensated stream.
Adding translation improves both metrics further.
Under fast FSM motion, the translation term has a larger effect because the
motion of $F_1$ is stronger.

\begin{table}[t]
  \centering
  \caption{Ablation of rotational and translational compensation.
  Higher density and IWE variance indicate sharper alignment.}
  \label{tab:ablation}
  \setlength{\tabcolsep}{4pt}
  \renewcommand{\arraystretch}{1.15}
  {\footnotesize
  \begin{tabular}{|l|l|c|c|}
    \hline
    Condition & Method & Dens. & IWE var. \\
    \hline
    \multirow{3}{*}{Fast motion}
      & Uncompensated & 1.887 & 1.444 \\
    \cline{2-4}
      & Rotation only & 5.956 & 11.526 \\
    \cline{2-4}
      & Rot.\ + trans.\ (Ours) & \textbf{6.829} & \textbf{13.554} \\
    \hline
    \multirow{3}{*}{Slow motion}
      & Uncompensated & 1.021 & 0.0136 \\
    \cline{2-4}
      & Rotation only & 1.076 & 0.0150 \\
    \cline{2-4}
      & Rot.\ + trans.\ (Ours) & \textbf{1.081} & \textbf{0.0152} \\
    \hline
  \end{tabular}}
\end{table}

\section{Conclusion}
\label{sec:conclusion}
In this paper, we present an FSM-driven motion compensation pipeline for a
fixed event camera.
Tip-tilt measurements define a virtual camera with rotational and
translational ego-motion, and events are warped in closed form without
estimating motion from the event stream.
Two main experiments were conducted to assess motion compensation and moving object
detection under active FSM
steering.
Compared to event-only optimization-based methods, the proposed approach has a lower
computational cost and the full pipeline runs in real-time, while
reaching comparable pixel-event density and IWE variance under different FSM
motions.
It also remains effective under low light and when moving objects dominate the event stream, where optimization-based methods fail. Moreover, compared to uncompensated events, the compensated events improve reliable moving object detection during active steering. As future work, we plan to actively track a fast-moving object
with the FSM and the event camera, with the full pipeline running at very
high-speed.






\bibliographystyle{IEEEtran}
\bibliography{mybib}

\end{document}